\pdfoutput=1
\documentclass{ws-ijalp}
\usepackage[numbers,super]{natbib}
\usepackage{orcidlink}
\usepackage{CJKutf8}
\usepackage{graphicx}
\usepackage{amsmath}            
\usepackage{booktabs}           
\usepackage{tabularx}           
\usepackage{array}              
\usepackage{tikz}               
\usetikzlibrary{positioning,arrows.meta}
\usepackage{hyperref}           
\usepackage{pgfplots}
\pgfplotsset{compat=1.18}
\usepgfplotslibrary{groupplots}
\newcommand{\expr}[1]{\texttt{#1}}               
\newcommand{\bwd}{\ensuremath{\ddagger}}          
\newcommand{\tok}[1]{\texttt{<|swwc:#1|>}}        
\newcommand{\tgold}{\textsc{Gold}}
\newcommand{\tcases}{\textsc{Cases}}
\newcommand{\tvthree}{\textsc{V03}}

\newcommand{\pat}[1]{\mbox{#1}}

\begin{document}
\begin{CJK}{UTF8}{gbsn}

%

\markboth{L. Weigang et al.}{SWWC-BNF: From In-Context Learning to Internalization in LLMs}

\catchline{}{}{}{}{}

\title{SWWC-BNF: A Computable Six-Writings Formalism for Chinese Word-Level Morphology, from In-Context Learning to Fine-Tuned Internalization in LLMs}

\author{Li Weigang\,\orcidlink{0000-0003-1826-1850}$^{1,*}$,
Felipe Ofugi Hara\,\orcidlink{0009-0000-7844-5083}$^{2}$,
Ana Sofia Schweizer Silvestre\,\orcidlink{0000-0002-7219-986X}$^{1}$,
Jaqueline Vasconcelos Braga\,\orcidlink{0009-0004-7970-9473}$^{3}$,
Claudio Reis Rodrigues\,\orcidlink{0009-0001-7302-0534}$^{4}$,
Wellington Jonathan de Souza Rodrigues\,\orcidlink{0009-0007-3963-5870}$^{1}$}

\address{$^{1}$Department of Computer Science, PPGI/IE, University of Bras\'{\i}lia, Bras\'{\i}lia, Brazil\\
$^{2}$Department of Mechanical Engineering, PPMEC, University of Bras\'{\i}lia, Bras\'{\i}lia, Brazil\\
$^{3}$Graduate Program in Design (Information and Interaction Design), University of Bras\'{\i}lia, Bras\'{\i}lia, Brazil, and Goi\'as Innovation Laboratory (LIGO), Goi\^ania, Brazil\\
$^{4}$Graduate Program in Environmental Technology and Water Resources, University of Bras\'{\i}lia, Bras\'{\i}lia, Brazil\\[4pt]
weigang@unb.br, felipeofugi@hotmail.com, anasofia.s.silvestre@gmail.com,
jaqvasconcelos@gmail.com, bycrr01@gmail.com, wellpriz@gmail.com\\
$^{*}$Corresponding author}





\maketitle  


\begin{abstract}
Large language models (LLMs) read Chinese compounds as subword tokens, leaving the relation between characters implicit: 计算 `to calculate' and 算计 `to scheme' share their characters but not their structure. SWWC-BNF (Six-Writings Word Coding in Backus--Naur Form) makes this structure explicit, writing each compound as a tree of operators; with its character-level counterpart SWPC-BNF, it gives Chinese a recursive representation that is interpretable and computable. We present the complete v2.2 formalism, with 29 operators in four layers. In earlier work, commercial LLMs applied the grammar from a single prompt, and a pipeline with human verification annotated 3,000 high-frequency words with it. Here we ask whether a small open model can internalize the grammar in its weights. We fine-tune Gemma~4~E4B with LoRA on 8,016 trilingual examples, writing the notation with 44 dedicated tokens. On held-out human-verified words, item accuracy rises from 6.9\% with the rules in the prompt and 35.7\% with two worked examples to 64--67\% after fine-tuning. The fine-tuned model learns the notation and applies its realization rules almost perfectly. It learns the semantic choice of operator only in part: on the analysis task, it is right on only 53--55\% of unseen words. Most errors confuse operator families, as the untrained model does. Dedicated tokens, morpheme rationales and longer training do not change this beyond seed variation. Grammar-constrained decoding, better lexical data and a study of inter-annotator agreement are the next steps. 
\end{abstract}

\keywords{Chinese word formation; SWWC-BNF; formal grammar; large language models; in-context learning; parameter-efficient fine-tuning.}


\section{Introduction}\label{sec:intro}
\begingroup
\renewcommand{\thefootnote}{}%
\footnotetext{Preprint of an article submitted for consideration in \textit{International Journal of Asian Language Processing} \copyright\ 2026 World Scientific Publishing Company, \url{https://www.worldscientific.com/worldscinet/ijalp}}%
\endgroup
Chinese characters combine into words, and words into sentences, but the step from characters to words is not mere concatenation.  \cite{wang1985zhongguo,liu2009} A Chinese character is already a meaningful morpheme, \cite{XuShen1963,WangNing2015}  so a compound exposes much of its compositional logic on the surface: 火车 `train' is a 车 `vehicle' of the 火 `fire' kind, whereas 计算 `to calculate' joins two near synonyms.\cite{liu2009,Packard2000,CeccagnoScalise2006} Psycholinguistic studies show that readers decompose such compounds and draw on the meanings of their characters when they recognize them.\cite{Hsieh2025compositional}   In alphabetic languages, by contrast, meaning resides in the string as a whole, and the structure of a derived word often has to be reconstructed from its etymology. Chinese word formation is therefore unusually amenable to explicit, rule-based formalization.

Large language models (LLMs) do not represent this structure. Subword tokenizers\cite{Sennrich2016,KudoRichardson2018} store most frequent
two-character words as single tokens, so the relation between the characters is at best implicit in an embedding learned from co-occurrence. That relation may hold between a modifier and its head, two synonyms, or a verb and its object. Studies of tokenization and
of what models know about the components of Chinese characters and words find this knowledge partial and shaped by the tokenizer.\cite{Si2023,Haslett2025,Wu2025radicals,Yin2024} The pair 计算 `to calculate' and 算计 `to scheme' shows the problem: the same two characters in reversed order, and a difference in structure that no co-occurrence statistic over the two tokens makes explicit.

SWWC-BNF (Six-Writings Word Coding in Backus--Naur Form) makes word-internal structure explicit.\cite{li2026SWWC} It is the word-level counterpart of SWPC-BNF (Six-Writings Pictophonetic Coding in Backus--Naur Form), which encodes the composition of characters.\cite{Weigang2024,WeigangCosta2026,li2026SWPC} Both rest on the classical Six Writings (六书), with the principle, implicit in the \textit{Shuowen Jiezi}, that a finite set of components generates an unbounded set of characters,\cite{XuShen1963} and on the Backus--Naur Form, which expresses such generation as recursive production rules.\cite{Backus1960ALGOL} Following the standard description of word formation in Modern Chinese,\cite{liu2009} SWWC-BNF writes each compound as a tree whose leaves are characters and whose internal nodes are operators: coordination (CO), modifier--head (MH), verb--object (VO), subject--predicate (SP), complements, affixation, reduplication and a pragmatic layer. \cite{li2026SWWC} An orientation marker, \texttt{/} or \texttt{\ddag}, records the written order: \texttt{CO/<山,河>} realizes 山河 `mountains and rivers', and \texttt{CO\ddag<山,河>} realizes 河山. Because a mechanical function realizes every tree as a word, the representation is interpretable, since each tree names the relation between its parts, and computable, since expressions can be parsed, validated, compared and used as templates for new words.

This article extends our paper (IALP 2026),\cite{li2026SWWC} in which six commercial LLMs, four of them with no prior exposure to the formalism, acquired the grammar from a single in-context specification and applied it to eight case types, including orientation, nesting and pragmatic patterns. A multi-platform pipeline with human verification then annotated 3,000 high-frequency words, with 98--99\% first-pass acceptance over high- and mid-frequency vocabulary. 

We treat in-context prompting\cite{li2026SWWC} as an external probe and fine-tuning as a staged path toward embedding SWWC-BNF in an LLM, not as a benchmark of commercial platforms against open weights. The question is whether the grammar can move from the prompt into the weights of an open model, so that it works without the specification at every call. A model could master the notation and still fail at the decision it records: which relation holds between the morphemes of an unseen word. We therefore ask whether LLMs can acquire SWWC-BNF in context and whether it scales to annotation (RQ1, Section~\ref{sec:incontext}); whether parameter-efficient fine-tuning internalizes it in a small open model better than rules and worked examples in context (RQ2); whether dedicated tokens or a morpheme-level rationale help (RQ3; both in Section~\ref{sec:results}); and which errors remain, and why (RQ4, Section~\ref{sec:errors}).

We answer RQ2--RQ4 with Gemma~4~E4B,\cite{Gemma4} an open-weight model with 4.5 billion effective parameters, fine-tuned with LoRA\cite{Hu2022LoRA} on 8,016 trilingual examples built from the 3,000-word set. Item accuracy on held-out human-verified words rises from 6.9\% with the rules in the prompt and 35.7\% with two worked examples to 64--67\% after fine-tuning. The fine-tuned model applies the realization rules almost perfectly but learns the choice of operator only in part. Dedicated tokens, morpheme rationales and longer training do not change this beyond seed variation.

The conference paper\cite{li2026SWWC} contributed the operator inventory and recursive grammar, homomorphic with SWPC-BNF, a four-operation definition of computability (parsing, validation, similarity and generation), the six-platform in-context evaluation and the 3,000-word annotation; these are condensed here. This paper adds five contributions: (1) the complete v2.2 formalism, with its productions, realization function, redefined orientation marker and conventions (Section~\ref{sec:formalism}); (2) a human-verified gold bank of 2,997 words and a trilingual suite of eleven tasks, split by word with a leakage check (Sections~\ref{sec:incontext} and~\ref{sec:ftmethod}); (3) a non-invasive recipe that embeds SWWC-BNF in Gemma~4 through 44 renamed reserved vocabulary slots and LoRA, at under two GPU-hours per run (Section~\ref{sec:ftmethod}); (4) a controlled comparison of six conditions on three test sets, with three seeds and paired bootstrap intervals, including negative results for dedicated tokens, morpheme rationales and longer training (Sections~\ref{sec:setup} and~\ref{sec:results}); and (5) an error analysis that separates the notation from the choice of operator and motivates grammar-constrained decoding (Section~\ref{sec:errors}). Section~\ref{sec:related} reviews related work, Section~\ref{sec:discussion} discusses the findings and limitations, and Section~\ref{sec:conclusion} concludes.

\section{Related Work}\label{sec:related}

\paragraph{Six Writings and formal grammars.}
The Six Writings (六书) are the classical taxonomy of Chinese character formation, transmitted by the \textit{Shuowen Jiezi}.\cite{XuShen1963} Modern character morphology analyzes each character as a structured composition of components,\cite{WangNing2015} and Feng described the structure of Chinese characters with a context-free grammar.\cite{Feng2006} Weigang et al.\ operationalized the Six Writings for language models as six-writings pictophonetic coding (SWPC).\cite{Weigang2024} SWPC-BNF turned this coding into a recursive grammar of character composition, validated on 3,866 characters and components\cite{WeigangCosta2026} and evaluated in context on LLMs.\cite{li2026SWPC} SWWC-BNF carries the same design to the level of words.\cite{li2026SWWC} Both take their notation from the Backus--Naur Form introduced to define ALGOL,\cite{Backus1960ALGOL} and both are context-free grammars in the sense of Chomsky.\cite{Chomsky1956} BNF is the standard tool for programming languages, but it has rarely been applied to the morphology of a natural language.

\paragraph{Chinese compound morphology.}
The operators of SWWC-BNF follow standard descriptions of Mandarin word formation.\cite{wang1985zhongguo,liu2009,Packard2000} These works classify compounds as coordinate, modifier--head, verb--object, subject--predicate, verb--complement, affixal and reduplicative, and they document phenomena that rules capture only in part, such as separable words (离合词), grammaticalization and semantic drift. SWWC-BNF marks lexicalized compounds explicitly, while separable words remain an open question (Section~\ref{sec:discussion}). Linguistic work classifies compounds by the relation between their constituents and by the position of the head.\cite{CeccagnoScalise2006} Derivation with affix-like morphemes has been analyzed as constructional schemas,\cite{arcodia2011construction} which bears on the fuzzy boundary between suffixation and modification that also troubles our models (Section~\ref{sec:errors}). Coordinate compounds divide into synonymous, related and opposite types,\cite{jiang2018semantic} a distinction that SWWC-BNF encodes as subtypes of coordination (Section~\ref{sec:inventory}).

\paragraph{Word-internal structure in NLP.}
Computational work has mostly used word-internal structure to help segmentation and parsing. Closest to ours, Gong et al.\ annotated the internal structure of more than 30,000 words as dependency trees with 11 relation labels and trained parsers on them.\cite{gong2021indepth} Our setting differs in three ways: the target is a generative grammar with orientation, a pragmatic layer and lexicalization marks rather than a dependency tree; the analyzer is a general-purpose LLM that writes the tree as text; and the evaluation also covers generation, validation and inference. MorphEval evaluates the knowledge LLMs have of Chinese morphemes,\cite{Yin2024} and Zhang et al.\ find that LLMs do not fully exploit the grammar rules of treebanks when they parse.\cite{zhang2025selfcorrection} This agrees with our finding that the hard step is choosing the relation, not writing the notation.

\paragraph{Tokenization and sub-word knowledge.}
Mainstream LLM tokenizers work at the subword or byte level\cite{Sennrich2016,KudoRichardson2018,wang2020neural} and turn frequent Chinese words into single tokens. Proposals to expose structure below the word include sub-character tokenization\cite{Si2023} and glyph and pinyin embeddings.\cite{sun2021chinesebert} LLMs have only partial knowledge of radicals and of how characters are composed,\cite{Wu2025radicals} and tokenization changes what they represent about Chinese characters.\cite{Haslett2025} A model must infer the characters of a token from distributional evidence,\cite{kaushal2022tokens} and mixed character--word tokenization weakens LLMs in Chinese spelling correction.\cite{li2024cllm} We observe the same mechanism when our models spell out a word (Section~\ref{sec:errors}). SWWC-BNF leaves the tokenizer unchanged and supplies the structure as an explicit notation, first in the prompt and then in the weights.

\paragraph{New tokens, fine-tuning and in-context learning.}
New symbols are usually added to a pretrained model by appending rows to its embedding matrix, initialized at the mean of the existing embeddings;\cite{hewitt2021initializing} Cui et al.\ extended the vocabulary of LLaMA for Chinese in this way.\cite{cui2023efficient} We reuse 44 of Gemma~4's reserved unused tokens, which gives each symbol its own embedding without resizing the vocabulary, and initialize them at the mean. We adapt the model with LoRA.\cite{Hu2022LoRA} Whether a new task is better taught in context\cite{brown2020language} or by fine-tuning is debated. Few-shot parameter-efficient fine-tuning can be more accurate and cheaper than in-context learning,\cite{liu2022fewshot} but the two can only be compared fairly under matched conditions,\cite{mosbach2023fewshot} as we do with our baselines. Grammar prompting supplies a specialized grammar in the prompt,\cite{wang2023grammar} as our rules-only baseline does, and our morpheme format resembles chain-of-thought prompting\cite{wei2022chain} and training with rationales.\cite{hsieh2023distilling}

\paragraph{Grammar-constrained decoding.}
When outputs must follow a formal grammar, constrained decoding masks the tokens that would violate it. PICARD does so for SQL,\cite{scholak2021picard} grammar-constrained decoding extends the idea to structured NLP tasks without fine-tuning,\cite{geng2023grammar} and XGrammar makes it efficient for arbitrary context-free grammars.\cite{dong2025xgrammar} Hard constraints can distort the model's distribution, which motivates grammar-aligned decoding.\cite{park2024grammar} Fine-tuned models have been combined with such constraints for information extraction,\cite{schmidt2025grammar} and Znotins constrains a morphosyntactic parser with a morphological analyzer,\cite{znotins2026latvian} the closest analogue of our copy verifier (Section~\ref{sec:errors}).
%
\section{SWWC-BNF v2.2: Concepts and Formalization}\label{sec:formalism}
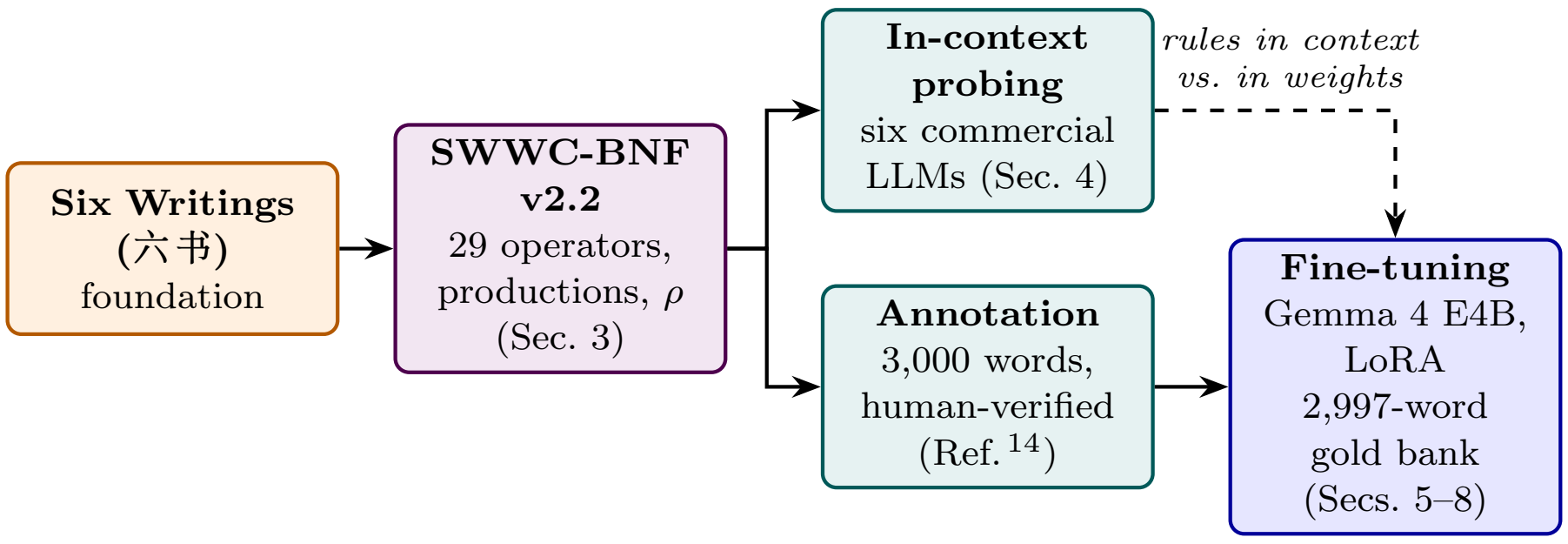
\begin{figure}[t]
\centering
\begin{tikzpicture}[
  box/.style={rectangle, rounded corners=3pt, draw, thick, minimum height=1.3cm,
              text width=2.3cm, align=center, font=\footnotesize, inner sep=3pt},
  theory/.style={box, fill=orange!12, draw=orange!70!black},
  formal/.style={box, fill=violet!10, draw=violet!60!black},
  evalc/.style={box, fill=teal!10, draw=teal!70!black},
  newc/.style={box, fill=blue!10, draw=blue!60!black},
  arr/.style={-{Stealth[length=2.2mm]}, thick}]
  \node[theory] (six) at (0,0)    {\textbf{Six Writings}\\\textbf{(六书)}\\foundation};
  \node[formal] (bnf) at (2.95,0)  {\textbf{\mbox{SWWC-BNF}}\\\textbf{v2.2}\\29 operators,\\productions, $\rho$\\(Sec.~3)};
    \node[evalc]  (icl) at (6.2,1.05) {\textbf{In-context}\\\textbf{probing}\\six commercial\\LLMs (Sec.~\ref{sec:incontext})};
  \node[evalc]  (ann) at (6.2,-1.05){\textbf{Annotation}\\3,000 words,\\human-verified\\(Ref.~\citealp{li2026SWWC})};
  \node[newc]   (ft)  at (9.3,-1.05){\textbf{Fine-tuning}\\Gemma~4~E4B, LoRA\\2,997-word gold bank\\(Secs.~\ref{sec:ftmethod}--\ref{sec:errors})};
  \draw[arr] (six) -- (bnf);
  \draw[arr] (bnf.east) -- ++(0.3,0) |- (icl.west);
  \draw[arr] (bnf.east) -- ++(0.3,0) |- (ann.west);
  \draw[arr] (ann) -- (ft);
  \draw[arr, dashed] (icl.east) -| node[pos=0.28, above, align=center, font=\scriptsize\itshape]{rules in context\\vs.\ in weights} (ft.north);
\end{tikzpicture}
\caption{Overview of the work. The IALP 2026 paper\cite{li2026SWWC} evaluated version 2 of SWWC-BNF as an external prompt and built the 3,000-word annotation, completed in v2.2; the fine-tuning branch represents our first staged step toward embedding the formalism inside an open LLM's weights.}
\label{fig:pipeline}
\end{figure}

Figure~\ref{fig:pipeline} gives an overview of the work. Version 2.2 of the grammar, presented in this section, was used for the annotation (Section~\ref{sec:incontext}) and for all fine-tuning experiments (Sections~\ref{sec:ftmethod}--\ref{sec:errors}).


Four principles govern SWWC-BNF. (1)~\textit{Production recursivity.} Every operator is a BNF production rule that rewrites a word $\langle W\rangle$ into characters or smaller sub-words, and nesting is unbounded. (2)~\textit{Explicit orientation.} The markers \texttt{/} and \texttt{\bwd} record the written order of the two arguments, so one operator and one pair of arguments describe both members of a reversed pair, as in 山河 and 河山. The role of each argument, such as modifier and head or subject and predicate, is fixed by the operator. (3)~\textit{Separation of structure and pragmatics.} Core relations between morphemes are kept apart from patterns that express aspect or the speaker's attitude, such as the tentative form 找一找 and the V-not-V question 去不去, which form a layer of their own. (4)~\textit{Ambiguity tolerance and lexicalization.} Compounds whose meaning is no longer compositional, such as 算计 against 计算, are marked as lexicalized; a template that fails to produce a word is marked as such, together with an alternative analysis; and semantic subtypes refine relations that the operator families leave open, such as synonymous coordination. Section~\ref{sec:inventory} and Table~\ref{tab:operators} give the operators that implement these principles.

\subsection{Operator inventory}\label{sec:inventory}

The conference paper \cite{li2026SWWC} listed 18 operators (v2). Annotating the first 1,000 words, together with two cross-platform experiments, exposed three recurring problems: near-synonym coordinations judged as other relations, no operator for adverbial modification, and inconsistent operator names (Section~\ref{sec:annotation}). Version 2.2 answers them with 29 operators in four layers (Table~\ref{tab:operators}). The core structural layer has coordination, modifier--head, verb--object, subject--predicate, prefixation, suffixation and reduplication.
Coordination has four semantic subtypes: synonymous (CO-SYN), antonymous (CO-ANT), sequential (CO-SEQ) and categorial (CO-CAT). Modification has four subtypes, attributive (MH-ATT), classifying (MH-CLS), simile (MH-SIM) and locative (MH-LOC), plus MH-ADV for adverbial modification. Reduplication has subtypes for kinship terms, distribution, degree and tentative aspect, plus the AABB pattern (RED2). The complement layer keeps resultative (RC) and directional (DC) complements. Version 2.2 removed the older verb--complement operator VC, whose examples were all resultative or directional. The pragmatic layer has the tentative (TRY), repetitive (REP) and disjunctive, V-not-V (DISJ) operators, all wrapped in a pragmatic marker, \expr{PRA/<...>}. The meta-layer marks lexicalized compounds (LEX), which may carry a reliability tag, and template failures (UNF) with an alternative analysis (ALT).

\begin{table}[t]
\tbl{The SWWC-BNF v2.2 operator inventory. $A$, $B$ are sub-words; the realization column gives the written word. Orientation \bwd{} (reversed order) is defined for CO, MH and SP only.}
{\footnotesize
\begin{tabularx}{\textwidth}{@{}>{\raggedright\arraybackslash}p{3.7cm} >{\raggedright\arraybackslash}p{2.15cm} >{\raggedright\arraybackslash}X@{}}
\toprule
\textbf{Operators} & \textbf{Realization} & \textbf{Examples} \\
\midrule
\multicolumn{3}{@{}l}{\textit{Core structural layer}} \\
CO, CO-SYN, CO-ANT, CO-SEQ, CO-CAT & $AB$ (/), $BA$ (\bwd) & 朋友 = \expr{CO-SYN/<朋,友>}\newline 河山 = \expr{CO\bwd<山,河>} \\
MH, MH-ATT, MH-CLS, MH-SIM, MH-LOC, MH-ADV & $AB$ (/), $BA$ (\bwd) & 火车 = \expr{MH-CLS/<火,车>}\newline 雪白 = \expr{MH-SIM/<雪,白>} \\
VO & $AB$ & 吃饭 = \expr{VO/<吃,饭>} \\
SP & $AB$ (/), $BA$ (\bwd) & 地震 = \expr{SP/<地,震>}\newline 动心 = \expr{SP\bwd<心,动>} \\
PRE, SUF & $AB$ & 第一 = \expr{PRE/<第,一>}\newline 桌子 = \expr{SUF/<桌,子>} \\
RED, RED-KIN, RED-DIST, RED-DEG, RED-TRY & $AA$ & 爸爸 = \expr{RED-KIN/<爸>}\newline 天天 = \expr{RED-DIST/<天>} \\
RED2 & $AABB$ & 高高兴兴 = \expr{RED2/<高,兴>} \\
\midrule
\multicolumn{3}{@{}l}{\textit{Complement layer}} \\
RC, DC & $AB$ & 提高 = \expr{RC/<提,高>}\newline 提出 = \expr{DC/<提,出>} \\
\midrule
\multicolumn{3}{@{}l}{\textit{Pragmatic layer}} \\
TRY (inside PRA) & $APA$ & 看一看 = \expr{PRA/<TRY/<看,一>>} \\
REP (inside PRA) & $APAQ$ & 走来走去 = \expr{PRA/<REP/<走,CO/<来,去>>>} \\
DISJ (inside PRA) & $A$\,不\,$A$ & 是不是 = \expr{PRA/<DISJ/<是,不>>} \\
\midrule
\multicolumn{3}{@{}l}{\textit{Meta-layer}} \\
LEX & inner tree & 知道 = \expr{LEX[CO-SYN/<知,道>]} \\
UNF, ALT & inner tree & \expr{UNF/<CO/<大,石>>}\newline \expr{ALT/<MH-ATT/<大,石>>} \\
\bottomrule
\end{tabularx}}
\label{tab:operators}
\end{table}

\subsection{Productions and realization}\label{sec:productions}

\begin{figure}[t]
\centering
\begin{minipage}[b]{0.40\textwidth}
\centering
\begin{tikzpicture}[
  op/.style={draw, rounded corners=2pt, fill=blue!10, font=\footnotesize\ttfamily, inner sep=2.5pt, minimum height=5mm},
  lf/.style={font=\normalsize, inner sep=1pt},
  level 1/.style={sibling distance=24mm, level distance=10mm},
  level 2/.style={sibling distance=13mm, level distance=10mm},
  level 3/.style={sibling distance=9mm, level distance=10mm},
  edge from parent/.style={draw, thick}]
  \node[op] {SUF/}
    child {node[op] {PRE/}
      child {node[lf] {老}}
      child {node[op] {SUF/}
        child {node[lf] {哥}}
        child {node[lf] {们}}}}
    child {node[lf] {儿}};
\end{tikzpicture}\\[2mm]
{\small (a) 老哥们儿 `old buddies' $=$\\\expr{SUF/<PRE/<老,SUF/<哥,们>>,儿>}}
\end{minipage}\hfill
\begin{minipage}[b]{0.56\textwidth}
\centering
{\small 朋友 `friend' $=$ \expr{CO-SYN/<朋,友>}}\\[3mm]
\begin{tikzpicture}[
  node distance=1.2mm,
  sw/.style={draw, rounded corners=1.5pt, fill=orange!25, font=\scriptsize\ttfamily, minimum height=6mm, inner sep=2pt},
  ch/.style={draw, dashed, rounded corners=1.5pt, font=\normalsize, minimum height=6mm, inner sep=2pt}]
  \node[sw] (t1) {CO-SYN};
  \node[sw, right=of t1] (t2) {/};
  \node[sw, right=of t2] (t3) {<};
  \node[ch, right=of t3] (t4) {朋};
  \node[sw, right=of t4] (t5) {,};
  \node[ch, right=of t5] (t6) {友};
  \node[sw, right=of t6] (t7) {>};
\end{tikzpicture}\\[2mm]
{\scriptsize Shaded: one SWWC token each (\tok{CO-SYN}, \tok{/}, \dots);\\ dashed: ordinary text, tokenized as before.}\\[1mm]
{\small (b) The same notation as SWWC tokens (Section~\ref{sec:ftmethod}).}
\end{minipage}
\caption{SWWC-BNF as a tree and as the token sequence the fine-tuned model writes. Operators are internal nodes and characters are leaves; $\rho$ reads the leaves in the order given by the orientation markers.}
\label{fig:tree}
\end{figure}
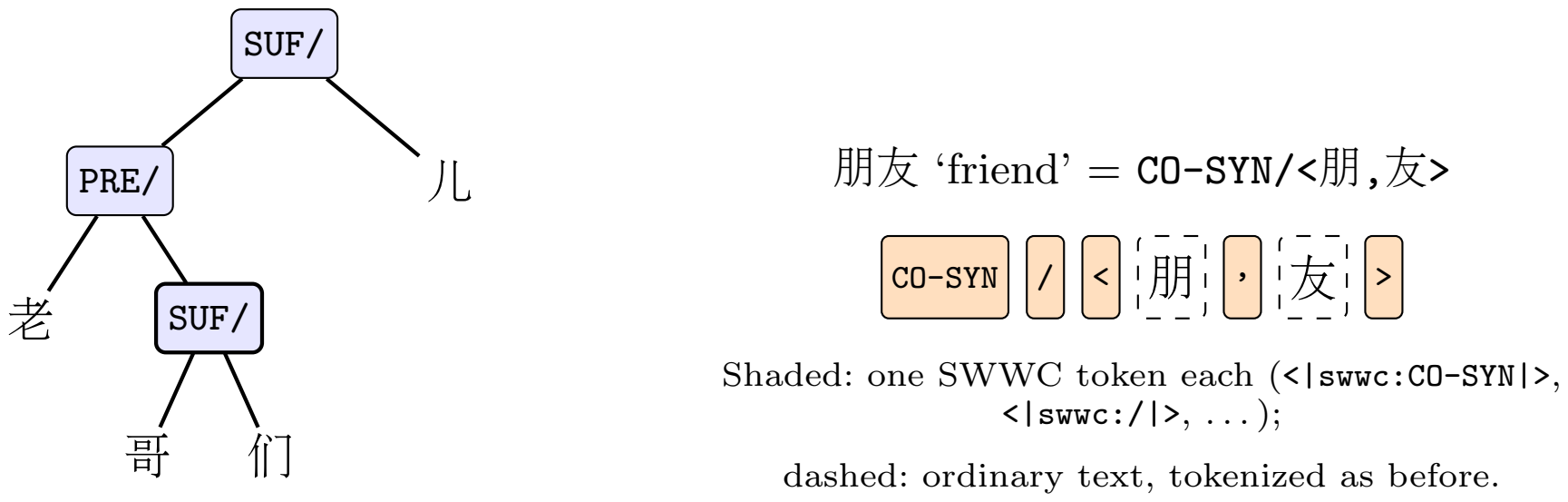

Like the character-level productions of SWPC-BNF,\cite{WeigangCosta2026} the word-level productions are written in Backus--Naur Form:\cite{Backus1960ALGOL}
{\thickmuskip=4mu\thinmuskip=2mu
\begin{equation}
\begin{split}
& \langle W\rangle ::= \langle C\rangle \mid \texttt{CO}\,d\,\texttt{<}W,W\texttt{>} \mid \texttt{MH}\,d\,\texttt{<}W,W\texttt{>} \mid \texttt{SP}\,d\,\texttt{<}W,W\texttt{>} \mid \texttt{VO/<}W,W\texttt{>} \mid \texttt{RC/<}W,W\texttt{>}\\
& \quad \mid \texttt{DC/<}W,W\texttt{>} \mid \texttt{PRE/<}X,W\texttt{>} \mid \texttt{SUF/<}W,X\texttt{>} \mid \texttt{RED/<}W\texttt{>} \mid \texttt{RED2/<}W,W\texttt{>} \mid \texttt{LEX[}W\texttt{]}\\
& \quad \mid \texttt{PRA/<TRY/<}W,P\texttt{>>} \mid \texttt{PRA/<REP/<}W,\texttt{CO/<}P,Q\texttt{>>>} \mid \texttt{PRA/<DISJ/<}W,N\texttt{>>},
\end{split}
\label{eq:grammar}
\end{equation}}

where $W$ abbreviates $\langle W\rangle$, $\langle C\rangle$ is a single character, $d \in \{/,\ddagger\}$ is the orientation, $X$ an affix, $P$ and $Q$ pragmatic morphemes (一, 来, 去) and $N$ a negation (不, 没). The subtypes of CO, MH and RED follow the same productions as their families, and recursion depth is unbounded. The meta-operators UNF and ALT are not productions: they annotate a template that yields no word and its alternative analysis. A realization function $\rho$ maps a tree $t$ to the written word. For a leaf character $c$, $\rho(c)=c$. For a concatenative operator op (CO, MH, SP, VO, RC, DC, PRE, SUF and their subtypes) and sub-trees $A$ and $B$,

\begin{equation}
\rho(\texttt{op/<}A,B\texttt{>}) = \rho(A)\,\rho(B), \qquad \rho(\texttt{op}\ddagger\texttt{<}A,B\texttt{>}) = \rho(B)\,\rho(A).
\label{eq:concat}
\end{equation}
Reduplication, the pragmatic operators and the wrappers realize as
\begin{equation}
\begin{gathered}
\rho(\texttt{RED/<}A\texttt{>}) = \rho(A)\rho(A), \qquad \rho(\texttt{RED2/<}A,B\texttt{>}) = \rho(A)\rho(A)\rho(B)\rho(B),\\
\rho(\texttt{TRY/<}A,P\texttt{>}) = \rho(A)\rho(P)\rho(A), \qquad \rho(\texttt{REP/<}A,\texttt{CO/<}P,Q\texttt{>>}) = \rho(A)\rho(P)\rho(A)\rho(Q),\\
\rho(\texttt{DISJ/<}A,N\texttt{>}) = \rho(A)\rho(N)\rho(A), \qquad \rho(\texttt{PRA/<}T\texttt{>}) = \rho(\texttt{LEX[}T\texttt{]}) = \rho(T), \texttt{for any T}.
\end{gathered}
\label{eq:special}
\end{equation}
An expression is \textit{well formed} if every node uses a known operator with the right number of arguments and a permitted orientation. It \textit{generates} a word $w$ if, in addition, $\rho(t)=w$. Both checks are mechanical. They make the four operations of the conference paper computable: parsing and validation check an expression against Eq.~(\ref{eq:grammar}), similarity compares two trees node by node, and generation fills a template and applies $\rho$. The same checks drive the scorer and the leakage check of the fine-tuning experiments (Section~\ref{sec:ftmethod}). Figure~\ref{fig:tree} shows a three-level example.

\subsection{Orientation across levels and conventions}\label{sec:conventions}

The pair \texttt{/} and \texttt{\bwd} is shared with the character level: SWPC-BNF uses it to orient the components of a character, as in the placement of a radical, and SWWC-BNF reuses it for the order of the constituents of a word, so one notation covers physical layout and word order. This paper fixes its meaning at the word level. The arguments are always written in the order of their roles, which the operator defines (modifier before head, subject before predicate), and \bwd{} only reverses the written order: \expr{CO/<山,河>} $=$ 山河, \expr{CO\bwd<山,河>} $=$ 河山 and 动心 $=$ \expr{SP\bwd<心,动>}. The conference paper described \texttt{/} and \texttt{\bwd} as marking which argument is the semantic head; that reading clashes with operators whose head position is already fixed, such as MH, and is replaced here. A reversed surface order, however, does not always reverse the structure. 白雪 `white snow' is \expr{MH-ATT/<白,雪>}, an attribute and its head, whereas 雪白 `snow-white' is \expr{MH-SIM/<雪,白>}, with snow as the standard of comparison for white. The conference paper treated this pair as a boundary condition and proposed a head-anchor operator; version 2.2 handles it with the MH subtypes instead.

The V03 test and the v2.2 specification were written at different times, and V03 keeps part of the older notation. We fix two conventions. Legacy operators in questions are recognized and converted to v2.2: VC becomes RC or DC, and TRY with a negation becomes DISJ. ABB words, which the specification does not cover, follow the form that V03 uses for 干巴巴, \expr{CO/<A,RED/<B>>}. V03 also writes 动心 as \expr{SP‡<P,S>}, in the order of the conference reading; our references follow the orientation rule above. The full conversion table is in the supplementary material.
%

\section{Annotation and In-Context Learnability}\label{sec:incontext}\label{sec:annotation}

The conference paper\cite{li2026SWWC} tested SWWC-BNF with commercial LLMs in two ways: as a tool for annotating a large vocabulary, and as a grammar that LLMs can learn from a single prompt. This section summarizes its findings, which answer RQ1. 

\subsection{A 3,000-word annotated set}\label{sec:reliability}\label{sec:review}

We annotated 3,000 high-frequency words, covering 74.8\% of cumulative word frequency, in six rounds. \cite{li2026SWWC} In each round, three LLM platforms proposed, checked and verified the annotations, and a human reviewer made the final decision. The first 1,000 words exposed the three problems that led to v2.2 (Section~\ref{sec:inventory}). After the revision, the agreement between two LLM annotators (Qwen and Yuanbao) rose from 74.6\% to 96.1\%. In the next three rounds, the human reviewer accepted 98--99\% of the pipeline's annotations without revision, also when the first annotator was replaced by another platform, so the result did not depend on a single LLM. The last round (words 2,501--3,000) fell to 82.6\%. We attribute the drop to a coverage limit of v2.2 rather than to a weaker pipeline: these words are an order of magnitude rarer than those on which the boundary between coordination and modification and the criteria for suffixes had been calibrated (Section~\ref{sec:discussion}).

A manual consolidation then unified recurring lexical families, such as the suffixes 于 and 然 and the classifiers 个, 些 and 种, and an independent review by a further platform found 46 errors, among them CO conflated with CO-SYN, all of which were corrected. The review also raised three questions about the framework: whether to retire VC, which v2.2 has done; whether to mark separable words; and whether RED-DEG needs further subtypes. The last two remain open (Section~\ref{sec:discussion}). After grammar checks, 2,997 words of the set form the human-verified gold bank used for training and evaluation in Sections~\ref{sec:ftmethod}--\ref{sec:errors}.

\subsection{Learning the grammar in context}\label{sec:protocol}\label{sec:icscope}

The in-context evaluation had two stages. In the Teaching Stage, a platform received in one prompt the operator inventory, the orientation rule and a few worked examples. \cite{li2026SWWC} In the Transfer Stage, it answered eight case types without worked examples: (1)~parsing and orientation, (2)~trap pairs such as 计算 and 算计, (3)~grammatical validity, (4)~similarity versus structural reversal, (5)~generation of out-of-vocabulary words from templates, (6)~decoding an expression into its word, (7)~deep recursive and pragmatic patterns, and (8)~inference of missing words from context. Six platforms took the test, four of them with no prior exposure to the formalism. All six applied the orientation markers correctly. All six recognized that the same-morpheme pairs of Case~2, such as 计算 `to calculate' and 算计 `to scheme', are not simple reversals but differ in meaning or part of speech. All six produced the nested and patterned expressions of Case~7, including the three-level analysis of 老哥们儿 drawn in Fig.~\ref{fig:tree}. 

The test also surfaced two boundary conditions. A well-formed template can produce an unattested word, such as 小木师 for a carpenter (木匠), which the meta-layer marks as a template failure; and a reversed surface order need not reverse the structure, as in 白雪 and 雪白 (Section~\ref{sec:conventions}). The evaluation shows that large LLMs can acquire the grammar from one prompt, not how reliably they apply it, since each platform answered once and was judged qualitatively. The current revision of the test, V03, has 13 questions with 42 scored items; Sections~\ref{sec:ftmethod}--\ref{sec:results} use it verbatim as one of the test sets.

\section{Fine-Tuning Data and Method}\label{sec:ftmethod}
This section describes how the training data were built from the 3,000-word set and two complementary sources, and how Gemma~4~E4B was adapted.

\subsection{Data sources}\label{sec:data}
\paragraph{Gold bank.} The gold bank is the 3,000-word set of Section~\ref{sec:annotation}, annotated in SWWC-BNF v2.2 and verified by humans; we use the version of 18 November 2026. Of these words, 2,997 pass our grammar checks. Two words appear twice with different analyses, and one (越来越) uses a REP pattern that v2.2 does not define. The bank annotates mostly one level, as in 工程师 $=$ \expr{SUF/<工程,师>}, so we expand sub-words with the bank's own analyses. Since 工程 $=$ \expr{MH-CLS/<工,程>}, 工程师 becomes \expr{SUF/<MH-CLS/<工,程>,师>}. The bank barely contains the phenomena the V03 test asks for. It has one word with \bwd{} (产生), none with SP or RED2, two with TRY, REP or DISJ, 34 words of four or more characters and, as annotated before expansion, 12 trees of two or more levels.

\paragraph{Complementary lexicon.} To cover these phenomena, an AI assistant (Claude) wrote 578 additional words and 131 inverted pairs, 70 of them simple reversals and 61 traps. It also wrote a table with the class and sense of 1,412 characters (1,670 senses), used by the morpheme format (Section~\ref{sec:finetuning}). The grammar checks every line mechanically: the expression is well formed and generates the word. The linguistic analyses, however, were not verified by humans (Section~\ref{sec:discussion}). When a word appears in both sources, the gold bank prevails, which happens for 31 words.

We derived 377 forms mechanically from lists of verbs and two-character bases: \pat{V一V} (看一看), \pat{V来V去} (看来看去), \pat{V不V} (看不看) and AABB (高高兴兴).

\subsection{Tasks and splits}\label{sec:tasks}\label{sec:split}

We turned the eight cases of the V03 test (Section~\ref{sec:protocol}) into eleven tasks (Table~\ref{tab:tasks}): seven that correspond to the cases, and four basic skills the cases rely on (composing the word of an expression, naming the top-level operator, explaining an operator and converting legacy notation). Each task has two or three phrasings per language, one of them in the wording of V03; half of the examples are in English and a quarter each in Chinese and Portuguese. Questions write expressions in plain text and answers use the SWWC tokens (Section~\ref{sec:tokens}). A quarter of the decoding examples use synthetic trees that form no real word, so that the model must apply the realization rules, and validation questions contain deliberate errors. Examples of each task are in the supplementary material. 

We split by word, not by question, keeping both members of a pair and all forms of a verb in the same split; 10\% of the gold words and 12\% of the complementary words go to test. The 59 words and expressions that the V03 test set asks about or uses in its reference answers are excluded from training. A held-out word may appear in training only as an undecomposed leaf of a longer word (with 生产 held out, 生产力 enters as \expr{SUF/<生产,力>}), and the dataset builder stops if any training expression analyzes a held-out word; this check caught three real leaks during development. The final split has 8,016 training and 276 validation examples.

\begin{table}[t]
\tbl{Tasks, the V03 cases they mirror, and numbers of training examples and test questions.}
{\footnotesize\setlength{\tabcolsep}{4pt}
\begin{tabular}{@{}l c >{\raggedright\arraybackslash}p{4.6cm} r r r r@{}}
\toprule
\textbf{Task} & \textbf{Case} & \textbf{Input $\rightarrow$ output} & \textbf{Train} & \textbf{\tgold} & \textbf{\tcases} & \textbf{\tvthree} \\
\midrule
Analysis & 1, 7 & 1--8 words $\rightarrow$ one expression per word & 1,436 & 124 & 30 & -- \\
Layered analysis & 7 & words $\rightarrow$ one line per operator, inside out, then the expression & 769 & -- & 40 & 1 \\
Pairs & 1, 2, 4 & 1--6 pairs $\rightarrow$ both expressions, reversal verdict, explanation, similarity & 411 & -- & 24 & 3 \\
Validation & 3 & 1--5 expressions $\rightarrow$ valid / invalid / legacy, reason, correction & 1,500 & 60 & 40 & 1 \\
Template & 5 & template, example, morpheme pairs $\rightarrow$ filled expression and attestedness, or UNF + ALT & 600 & -- & 30 & 1 \\
Decoding & 6 & 1--6 expressions $\rightarrow$ layers and the generated word & 1,300 & 40 & 40 & 1 \\
Context & 8 & primitive morphemes, sentence with blanks $\rightarrow$ words, expressions, sentence & 500 & -- & 30 & 6 \\
Composition & -- & expression $\rightarrow$ word & 500 & -- & 20 & -- \\
StructKey & -- & word $\rightarrow$ top-level operator & 500 & 40 & -- & -- \\
Explanation & -- & operator $\rightarrow$ description and example & 200 & -- & -- & -- \\
Conversion & -- & legacy expression $\rightarrow$ v2.2 form & 300 & -- & 20 & -- \\
\midrule
\textbf{Total} & & & \textbf{8,016} & \textbf{264} & \textbf{274} & \textbf{13} \\
\bottomrule
\end{tabular}}
\label{tab:tasks}
\end{table}

\subsection{SWWC tokens in reserved vocabulary slots}\label{sec:tokens}

Each symbol of the notation becomes a single token of the form \texttt{<|swwc:}\dots\texttt{|>}. There are 44 such tokens: 33 operators, two orientations, five delimiters (\texttt{<}, \texttt{>}, \texttt{,}, \texttt{[}, \texttt{]}), and four reserved tokens not used in this work. The 33 operators are the 29 of v2.2, the PRA wrapper, and three operators that the V03 test set uses but v2.2 does not define. The first is the legacy VC, which we convert to RC or DC when scoring (Section~\ref{sec:conventions}). The other two are MOD for the \pat{A里AB} pattern (慌里慌张 $=$ \expr{MOD/<慌,里,慌张>}) and REP2 for \pat{X来Y去} (你来我去 $=$ \expr{PRA/<REP2/<你,我,来,去>>}). We keep MOD and REP2 as extensions and report the items that use them separately (Section~\ref{sec:rq2}). Characters remain ordinary text (Fig.~\ref{fig:tree}b). The prefix guarantees that ordinary text, including HTML, code or the string ``CO2'', is tokenized exactly as before.

Gemma~4~E4B has a vocabulary of 262,144 entries.\cite{Gemma4} Besides the input embedding table, which is tied to the output layer, it has per-layer embeddings that account for 2.82 billion of its 8 billion parameters. Appending 44 rows to both tables would require a second copy of about 5.6~GB in GPU memory. The vocabulary, however, already contains 6,227 reserved tokens (\texttt{<unused0>} to \texttt{<unused6226>}) that never occur in text. We give 44 of them the names of the SWWC tokens, so the vocabulary size and the tokenization of ordinary text are unchanged, and we verify both. The 44 rows are initialized at the mean of their table\cite{hewitt2021initializing} and are the only embedding rows trained, in both tables. With Gemma's tokenizer, a gold-bank expression takes 7.3 tokens on average with SWWC tokens and 7.4 as plain text. The tokens therefore do not shorten the notation. What they provide is a dedicated embedding for each symbol, and the plain-text condition B2 (Section~\ref{sec:conditions}) isolates their effect.

\subsection{Fine-tuning and answer formats}\label{sec:finetuning}

We fine-tune \texttt{google/gemma-4-E4B-it} with LoRA,\cite{Hu2022LoRA} using rank 16, $\alpha=32$ and dropout 0.05. The adapters cover the query, key, value and output projections of attention and the gate, up and down projections of the MLP in every language-model layer; the vision and audio towers are left out. Together with the 44 token rows, this gives 35.5 million trainable parameters, 0.44\% of the model. The loss is the cross-entropy of the response tokens only, including the end-of-turn token, so that the model learns to stop. We train for three epochs (1,503 steps) with AdamW at a learning rate of $2\times10^{-4}$, cosine decay, 5\% warm-up and an effective batch of 16. Training uses bf16 weights on one NVIDIA A100 with 80~GB. A run takes 1.5 to 1.9~hours, including validation, and peaks at 49--57~GB of GPU memory. To test whether longer training helps, we also trained for six epochs, with three seeds for the morpheme format and one for the direct format; these runs take 3.2 to 3.8~hours. Answers are generated greedily, with at most 1,200 new tokens (1,500 for the morpheme format). 

We compare two answer formats. In the \textit{direct} format, the answer starts with the expression (朋友 $=$ \expr{CO-SYN/<朋,友>}), so the operator token comes right after the equals sign. In the \textit{morpheme} format, the model first writes one step per operator, inside out. Each step gives the parts as they appear in the word, the class and sense of each single-character part, and the relation between the parts. The expression comes only at the end:

\begin{quote}\small\raggedright
\texttt{1. 工作者}\\
\texttt{- 工 (noun: work, labor, industry) + 作 (verb: to do, to make, to compose): 工 and 作 have close meanings and reinforce each other $\rightarrow$ synonym coordination}\\
\texttt{- 工作 + 者 (affix: one who): 者 is a suffix attached to the root 工作 $\rightarrow$ suffix}\\
\texttt{工作者 = }\expr{SUF/<CO-SYN/<工,作>,者>}
\end{quote}

The class and sense notes come from the AI-annotated character table (Section~\ref{sec:data}). They describe each morpheme as it is used in the word and are written without looking at the reference operator, so they can disagree with it. In tokens, the reference answers of the morpheme format are 28\% longer than the direct ones in the training set and 34\% longer in the test sets. Questions, splits and expected expressions are identical across the two formats. Only the form of the answers differs.

\section{Experimental Setup}\label{sec:setup}

\subsection{Test sets}\label{sec:testsets}
Gold has 264 questions (692 scored items) on gold-bank words held out from training, in four tasks: analysis (124 questions), validation (60), decoding (40) and StructKey (40). Its references are human-verified. Its analysis task covers 207 held-out words in 336 scored items, since 129 words are asked twice. Of these words, 95\% have two characters and 72\% are CO or MH, so the structure must be inferred from meaning rather than from form. Cases has 274 questions (622 items) in the format of the eight V03 cases, built from held-out complementary words, pairs and verb forms. Of its analysis items, 57\% have three to five characters, many in formal patterns (跑来跑去, 跑一跑). Its references come from the AI-generated complementary lexicon. V03 is the original test itself: 13 questions (42 items) copied verbatim, with reference answers that follow v2.2 and the conventions of Section~\ref{sec:conventions}. Each item is worth 2.4 percentage points. We treat Gold as the primary measure of generalization, V03 as the target protocol, and Cases as the complement for long and patterned words.

\subsection{Conditions}\label{sec:conditions}

Three conditions use the base model \texttt{gemma-4-E4B-it} without training: \textbf{B0} gives it the question only; \textbf{Rules only} adds a system prompt modeled on the Teaching Stage (Section~\ref{sec:protocol}), with the full v2.2 inventory, one example per operator, the orientation rule, the legacy conversions and the rules for reversals and template failures; and \textbf{B1} adds two worked examples of the same task, chosen deterministically. Three conditions are fine-tuned on the same data: \textbf{B2} writes the notation as plain text, \textbf{Direct} uses SWWC tokens and the direct format, and \textbf{Morphemes} uses SWWC tokens and the morpheme format (Section~\ref{sec:finetuning}). The base conditions are deterministic and run once per test set; each fine-tuned condition is trained with three seeds.

\subsection{Metrics}\label{sec:metrics}

Every answer is parsed with the grammar of Section~\ref{sec:productions} and compared with the reference item by item, an item being one word, pair, expression or blank. The primary measure is \textit{item accuracy}: every expression and field of the item is exactly right. Secondary measures are whether the expected expressions appear verbatim, whether the top-level operator family and orientation are right, a labeled-bracket F1 over (operator, orientation, substring) nodes in the spirit of PARSEVAL,\cite{black1991procedure} trap detection on pairs that are not simple reversals, and well-formedness. Since \expr{CO\bwd<A,B>} and \expr{CO/<B,A>} generate the same word, we also report, where it matters, a \bwd-equivalent score that accepts both; it does not apply to MH and SP, whose arguments have distinct roles. The similarity scale for pairs is given in the supplementary material; it decided a single item across all runs.

\subsection{Statistics and checkpoints}\label{sec:stats}\label{sec:selection}

For fine-tuned conditions we report the mean and standard deviation over three seeds. Differences between conditions are paired, in percentage points (pp), over the questions both conditions answered. We give 95\% intervals from a bootstrap of 2,000 resamples that redraws questions and seeds,\cite{koehn2004statistical} and an exact sign test over questions.\cite{dror2018hitchhiker} We resample questions rather than items, because the items of a question come from the same answer. When both sides come from the same trained models (with and without the copy verifier, or two checkpoints of the same runs), the bootstrap pairs the runs seed by seed. All results refer to the last checkpoint of each run. We also saved the checkpoint with the best accuracy on a fixed validation sample of 164 items held out from training. Section~\ref{sec:epochs} compares the two.


%
\section{Results and Comparisons}\label{sec:results}
This section answers RQ2 and RQ3 on the three test sets of Section~\ref{sec:testsets}.

\subsection{Fine-tuning versus rules in context (RQ2)}\label{sec:rq2}

\begin{table}[t]
\tbl{Item accuracy (\%) on the three test sets at the last checkpoint; numbers of scored items in parentheses. Base model: one deterministic run. Fine-tuned conditions: mean $\pm$ standard deviation over three seeds, except the six-epoch direct run (one seed). \bwd-eq.: accepting \expr{CO\bwd<A,B>} $=$ \expr{CO/<B,A>}; on \tvthree{} and \tgold{} it changes the scores by at most 0.3 pp.}
{\footnotesize
\begin{tabular}{@{}l c c c c@{}}
\toprule
\textbf{Condition} & \textbf{\tvthree{} (42)} & \textbf{\tcases{} (622)} & \textbf{\tcases{} \bwd-eq.} & \textbf{\tgold{} (692)} \\
\midrule
\multicolumn{5}{@{}l}{\textit{Base Gemma~4~E4B, no training}} \\
B0: question only & \phantom{0}0.0 & \phantom{0}0.0 & \phantom{0}0.0 & \phantom{0}0.0 \\
Rules only & \phantom{0}2.4 & \phantom{0}4.8 & \phantom{0}5.0 & \phantom{0}6.9 \\
B1: rules + 2 worked examples & 38.1 & 35.4 & 36.2 & 35.7 \\
\midrule
\multicolumn{5}{@{}l}{\textit{LoRA fine-tuning, three epochs (three seeds)}} \\
B2: plain-text notation & 55.6 $\pm$ 1.4 & 84.1 $\pm$ 0.3 & 84.7 $\pm$ 0.2 & 67.1 $\pm$ 0.2 \\
Direct: SWWC tokens & 56.3 $\pm$ 2.7 & 86.1 $\pm$ 1.1 & 87.0 $\pm$ 0.9 & 66.7 $\pm$ 1.9 \\
Morphemes: tokens + rationale & 61.1 $\pm$ 3.6 & 85.0 $\pm$ 0.5 & 87.4 $\pm$ 0.5 & 64.3 $\pm$ 1.4 \\
\midrule
\multicolumn{5}{@{}l}{\textit{LoRA fine-tuning, six epochs}} \\
Direct (one seed) & 54.8 & 85.4 & 86.0 & 66.9 \\
Morphemes (three seeds) & 60.3 $\pm$ 1.4 & 85.0 $\pm$ 1.5 & 87.5 $\pm$ 1.6 & 65.5 $\pm$ 1.8 \\
\midrule
\multicolumn{5}{@{}l}{\textit{Majority vote over the three seeds of three epochs (three times the inference cost)}} \\
B2 (vote) & 57.1 & 85.0 & 85.7 & 68.2 \\
Direct (vote) & 59.5 & 87.6 & 88.4 & 68.1 \\
Morphemes (vote) & 61.9 & 86.8 & 89.1 & 64.7 \\
\bottomrule
\end{tabular}}
\label{tab:main}
\end{table}

Table~\ref{tab:main} summarizes item accuracy. Without training, Gemma~4~E4B does not know SWWC-BNF: with the question alone (B0) it gets no item right, writing essays, ad-hoc notations or part-of-speech strings instead of expressions, and with the full specification in the prompt (rules only) it reaches 2.4--6.9\%. Two worked examples make a large difference: B1 reaches 35--38\% on all three sets, 28.8\,pp above rules only on Gold ($[23.9, 33.5]$; Table~\ref{tab:paired}). The small model can follow the notation once it sees it applied, but not from the rules alone, where the commercial platforms succeeded.

Fine-tuning goes further. On Gold, the three fine-tuned variants reach 64.3--67.1\%. The direct format beats B1 by 31.0\,pp ($[26.3, 35.6]$): it is better on 160 of the 264 questions and worse on 21 ($p<0.001$). The morpheme format and B2 beat B1 by 28.6 and 31.5\,pp. The gain covers all four tasks of Gold. From B1 to the direct format, analysis rises from 22.9\% to 55.1\%, validation from 37.6\% to 69.7\%, decoding from 71.0\% to 98.3\%, and StructKey from 12.5\% to 42.5\%. On Cases the gap is about 50\,pp. On V03 the direct format is 18.3\,pp above B1 ($[1.2, 31.3]$), but the sign test is not significant ($p=0.29$). With only 13 questions, the test counts just the direction of each difference (6 better, 2 worse), while the interval also weighs its size. The secondary measures move the same way and are all given in the supplementary material.

\begin{table}[t]
\tbl{Paired differences in item accuracy (A $-$ B, pp) at the last checkpoint, over the questions both conditions answered. Intervals: 95\% paired bootstrap; A$>$B / B$>$A: questions on which A scores higher / lower; $p$: exact sign test.}
{\footnotesize
\begin{tabular}{@{}l l r c c r@{}}
\toprule
\textbf{A $-$ B} & \textbf{Set} & \textbf{$\Delta$} & \textbf{95\% interval} & \textbf{A$>$B / B$>$A} & \textbf{$p$} \\
\midrule
B1 $-$ rules only & V03 & $+35.7$ & $[+17.8, +56.1]$ & 10 / 1 & 0.012 \\
 & Cases & $+30.5$ & $[+26.1, +34.9]$ & 124 / 2 & $<$0.001 \\
 & Gold & $+28.8$ & $[+23.9, +33.5]$ & 115 / 7 & $<$0.001 \\
\midrule
Direct $-$ B1 & V03 & $+18.3$ & $[+1.2, +31.3]$ & 6 / 2 & 0.29 \\
 & Cases & $+50.8$ & $[+46.1, +55.8]$ & 193 / 4 & $<$0.001 \\
 & Gold & $+31.0$ & $[+26.3, +35.6]$ & 160 / 21 & $<$0.001 \\
\midrule
B2 $-$ Direct & V03 & $-0.8$ & $[-5.8, +5.1]$ & 1 / 2 & 1.00 \\
 & Cases & $-2.0$ & $[-3.8, -0.1]$ & 19 / 40 & 0.009 \\
 & Gold & $+0.4$ & $[-2.2, +3.0]$ & 55 / 55 & 1.00 \\
\midrule
Morphemes $-$ Direct & V03 & $+4.8$ & $[-3.1, +11.8]$ & 4 / 1 & 0.38 \\
 & Cases & $-1.1$ & $[-3.4, +1.2]$ & 32 / 45 & 0.17 \\
 & Gold & $-2.4$ & $[-5.8, +1.0]$ & 61 / 84 & 0.067 \\
\midrule
Morphemes, 6 epochs & V03 & $-0.8$ & $[-10.5, +11.5]$ & 3 / 5 & 0.73 \\
\quad $-$ Morphemes & Cases & $+0.0$ & $[-2.2, +2.2]$ & 34 / 30 & 0.71 \\
 & Gold & $+1.2$ & $[-1.8, +4.0]$ & 61 / 53 & 0.51 \\
\bottomrule
\end{tabular}}
\label{tab:paired}
\end{table}

B1's errors are errors of content, not of format. Its answers follow the requested layout, but 48\% of its expressions in the analysis task of Gold pick the wrong operator family, against 27\% for the direct format (Section~\ref{sec:errors}). For reference, always answering \expr{CO-SYN/<A,B>} gets 30.7\% of the Gold analyses right, and always naming CO-SYN gets 22.5\% of StructKey. B1 stays below this constant guess (22.9\% and 12.5\%), and the direct format is 24 and 20\,pp above it. One scoring detail needs a caveat. In 26 validation items of Gold (and 7 of Cases), the expression to check is \expr{RED/<X>}, such as \expr{RED/<智>}, which generates the non-word 智智. The reference gives one correction (智慧 `wisdom'), but others are also valid (智能 `intelligent'), so these items may count correct answers as wrong. Without them, the direct format is unchanged at 31.0\,pp above B1 on Gold. Majority voting over the three seeds, item by item, adds 0.4 to 3.2\,pp; when no answer has a majority, we take the answer of the first seed. The gain is significant only on Cases and only for the direct and morpheme formats. Since voting triples the inference cost, we report it as a separate system.

\paragraph{What fine-tuning teaches.} The notation itself is easy: 98--100\% of the expressions written by fine-tuned models are well formed, but so are 94--98\% of B1's. Fine-tuning teaches the realization rules and part of the choice of operator. On Gold, decoding rises from 71.0\% to 98.3\%, expressions that do not generate the requested word fall from 8\% to 1--2\%, and expressions with the wrong operator family fall from 48\% to 25--27\% (Table~\ref{tab:errortypes}). On Cases and Gold, the tasks whose answer follows from an expression by rule are nearly solved. Decoding, composition, legacy conversion, template filling and context inference reach 95--100\% (conversion: 90\% in the six-epoch direct run). On V03, template items reach 47--60\% and context items 83\% (Section~\ref{sec:v03}). Analysis is the exception, and the contrast between test sets is sharp. On Cases, most long words follow formal patterns of affixation, reduplication and pragmatic marking, and analysis reaches 75--81\%. On Gold, 95\% of the words have two characters and the operator is a semantic decision, and analysis drops to 53--55\%. The fine-tuned models also learn, from the complementary data, the operators that the gold bank lacks or v2.2 does not define (SP, RED2, MOD and REP2). They get 83--90\% of the items that use these operators right, against 17--50\% for B1. These items are on Cases (86) and V03 (8), whose references were annotated by AI or written by the authors. Gold has only two.

\subsection{Dedicated tokens and morpheme rationales (RQ3)}\label{sec:rq3}

\paragraph{Dedicated tokens.} Writing the notation with dedicated tokens barely matters. B2 is the same fine-tuning in plain text. Its difference from the direct format (B2 $-$ direct) is $-0.8$\,pp on V03 and $+0.4$\,pp on Gold, with intervals around zero (Table~\ref{tab:paired}). Only on Cases, whose references were annotated by AI, is the direct format ahead, by 2.0\,pp ($p=0.009$). The tokens do not shorten the notation (Section~\ref{sec:tokens}), so they bring no efficiency gain either. They are also linked to a rare failure mode. In 11 of the 5,510 answers written with tokens, and in none of the 1,653 without, the model wrote a Bengali word where an operator should be, often a translation of the requested word (for 生产 `to produce', the Bengali word for `production'). Four more answers contain Bengali elsewhere, as a miscopied character or in a repetition loop. One answer emits raw reserved tokens (\texttt{<unused}\dots\texttt{>}), a hint that the failure is linked to the reused slots.

\paragraph{Morpheme rationales.} Writing the class and sense of each morpheme before the operator does not improve accuracy either: the differences from the direct format are $+4.8$\,pp on V03, $-1.1$\,pp on Cases and $-2.4$\,pp on Gold ($[-5.8, +1.0]$), and part of the last gap comes from copy errors (Section~\ref{sec:errors}). The rationale changes where the model errs rather than how often. Deep structures improve on V03 but get worse on Gold, with intervals too wide to settle the effect, and the rationale produces more copy errors and more expressions wrong only in the LEX mark.

\subsection{Training length and checkpoint selection}\label{sec:epochs}
\begin{figure}[t]
\centering
\begin{tikzpicture}
\begin{groupplot}[
  group style={group size=2 by 1, horizontal sep=1.45cm},
  width=0.5\textwidth, height=4.6cm,
  xlabel={Epoch}, xmin=0, xmax=6.2, xtick={0,1,2,3,4,5,6},
  grid=major, grid style={gray!20},
  tick label style={font=\scriptsize}, label style={font=\footnotesize},
  legend style={font=\scriptsize, draw=none}, legend cell align=left]
\nextgroupplot[ylabel={Validation item accuracy (\%)}, ymin=64, ymax=83, legend to name=curvelegend, legend columns=3]
  \addplot[blue!80!black, thick, mark=*, mark size=1.3pt] coordinates {(1.12,71.75) (1.493,74.19) (1.866,76.22) (2.24,76.42) (2.613,77.85) (3.0,78.66)};
  \addlegendentry{Direct, 3 ep.\ (mean)}
  \addplot[orange!90!black, thick, mark=square*, mark size=1.3pt] coordinates {(1.12,72.36) (1.493,72.56) (1.866,76.63) (2.24,76.63) (2.613,78.05) (3.0,78.25)};
  \addlegendentry{Morphemes, 3 ep.\ (mean)}
  \addplot[gray!70!black, thick, mark=triangle*, mark size=1.5pt] coordinates {(1.12,70.12) (1.493,71.95) (1.866,74.59) (2.24,75.41) (2.613,75.61) (3.0,75.41)};
  \addlegendentry{B2, 3 ep.\ (mean)}
  \addplot[blue!80!black, dashed, mark=o, mark size=1.3pt] coordinates {(1.12,68.29) (1.493,73.17) (1.866,72.56) (2.24,77.44) (2.613,80.49) (2.986,74.39) (3.359,78.66) (3.733,76.22) (4.106,76.83) (4.479,74.39) (4.852,77.44) (5.226,78.66) (5.599,78.66) (6.0,78.66)};
  \addlegendentry{Direct, 6 ep.\ (seed 1)}
  \addplot[orange!90!black, dashed, mark=square, mark size=1.3pt] coordinates {(1.12,67.89) (1.493,70.73) (1.866,72.97) (2.24,71.95) (2.613,74.59) (2.986,75.61) (3.359,73.98) (3.733,77.03) (4.106,77.03) (4.479,76.63) (4.852,77.64) (5.226,78.05) (5.599,77.85) (6.0,77.85)};
  \addlegendentry{Morphemes, 6 ep.\ (mean)}
\nextgroupplot[ylabel={Validation loss}, ymin=0.03, ymax=0.09, scaled y ticks=false, yticklabel style={/pgf/number format/fixed, /pgf/number format/precision=2}]
  \addplot[blue!80!black, thick, mark=*, mark size=1.3pt] coordinates {(0.373,0.0678) (0.747,0.0449) (1.12,0.0429) (1.493,0.0415) (1.866,0.0369) (2.24,0.0424) (2.613,0.0436) (3.0,0.0435)};
  \addplot[orange!90!black, thick, mark=square*, mark size=1.3pt] coordinates {(0.373,0.0732) (0.747,0.0532) (1.12,0.0456) (1.493,0.0422) (1.866,0.0379) (2.24,0.0454) (2.613,0.0446) (3.0,0.0446)};
  \addplot[gray!70!black, thick, mark=triangle*, mark size=1.5pt] coordinates {(0.373,0.0649) (0.747,0.0488) (1.12,0.0468) (1.493,0.0424) (1.866,0.0414) (2.24,0.0532) (2.613,0.0515) (3.0,0.0520)};
  \addplot[blue!80!black, dashed, mark=o, mark size=1.3pt] coordinates {(0.373,0.0867) (0.747,0.0491) (1.12,0.0460) (1.493,0.0363) (1.866,0.0423) (2.24,0.0481) (2.613,0.0424) (2.986,0.0432) (3.359,0.0502) (3.733,0.0490) (4.106,0.0532) (4.479,0.0579) (4.852,0.0570) (5.226,0.0574) (5.599,0.0584) (6.0,0.0586)};
  \addplot[orange!90!black, dashed, mark=square, mark size=1.3pt] coordinates {(0.373,0.0869) (0.747,0.0589) (1.12,0.0489) (1.493,0.0486) (1.866,0.0428) (2.24,0.0453) (2.613,0.0433) (2.986,0.0458) (3.359,0.0510) (3.733,0.0519) (4.106,0.0577) (4.479,0.0597) (4.852,0.0603) (5.226,0.0623) (5.599,0.0642) (6.0,0.0646)};
\end{groupplot}
\end{tikzpicture}\\[1mm]
\pgfplotslegendfromname{curvelegend}
\caption{Validation accuracy on the fixed sample used for checkpoint selection (left) and validation loss on all 276 validation examples (right). Solid lines: means of three 3-epoch seeds; dashed lines: six-epoch runs.}
\label{fig:curves}
\end{figure}
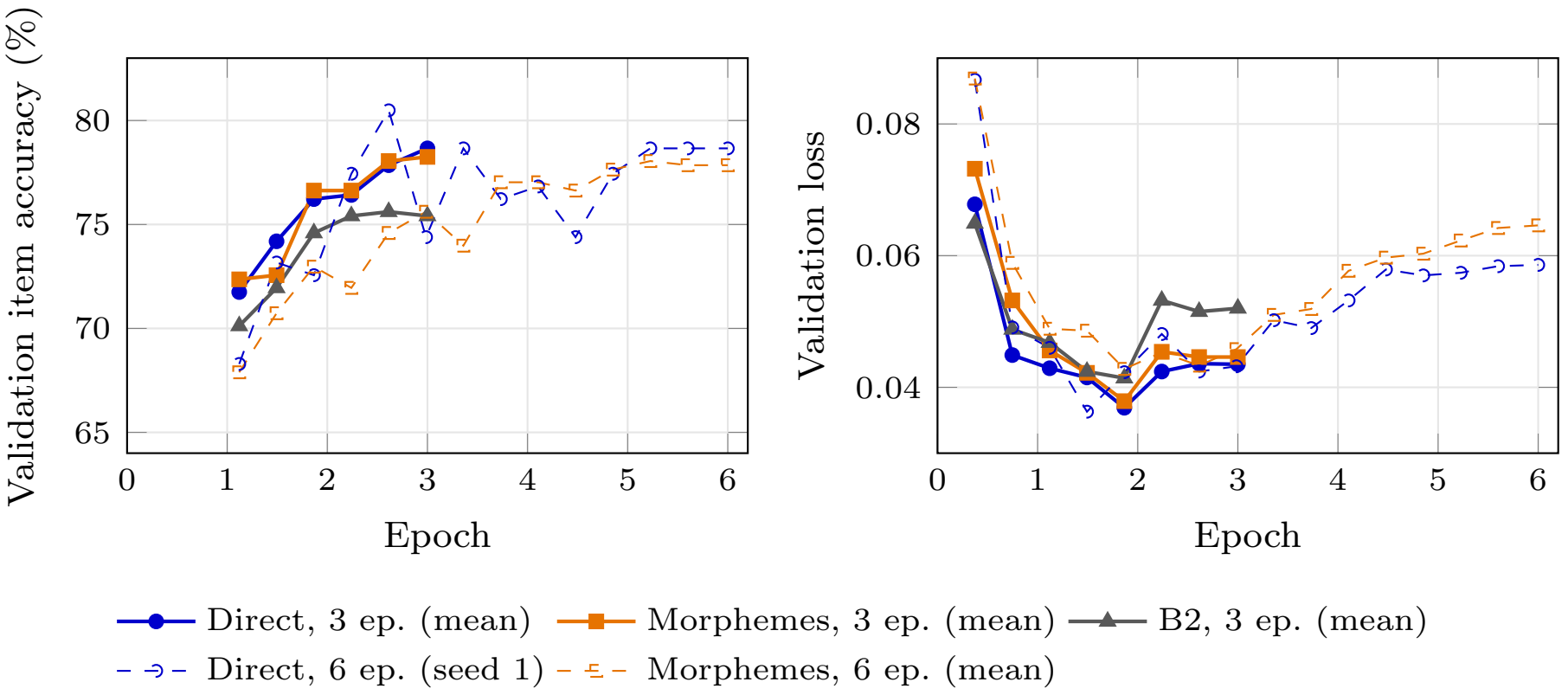

Training longer does not help. Validation accuracy levels off after epoch 2 at 75--79\% and stays there through six epochs (Fig.~\ref{fig:curves}). Validation loss reaches its minimum between epochs 1.5 and 1.9 (2.2 in one six-epoch run) and then rises. The model becomes overconfident on the reference tokens without answering worse. On the test sets, six epochs change the morpheme format by $+1.2$\,pp on Gold ($[-1.8, +4.0]$), 0.0\,pp on Cases and $-0.8$\,pp on V03 (Table~\ref{tab:paired}). The error profile is the same, and the training time doubles. A single seed would have suggested a gain of 2.5\,pp. Selecting the checkpoint by validation accuracy is noisy, because the best of 6 to 14 measurements on 164 items is biased upward. We fixed the rule of reporting the last checkpoint after one six-epoch run showed its selected checkpoint scoring below its last one on the test sets, and before evaluating the last checkpoints of the other runs. The comparison bears the rule out. The selected checkpoint was the last one in only 2 of the 13 runs, and it was not better on the test sets. On Gold, last $-$ selected ranges from $-0.2$ to $+2.2$\,pp, and the last checkpoint was equal or better in 13 of 15 comparisons (5 conditions $\times$ 3 test sets).

\subsection{The V03 test case by case}\label{sec:v03}
The fine-tuned runs nearly solve decoding and context inference (Cases 6 and 8). In Case~5 (templates), every run writes the expected expression for 农艺师 `agronomist' but calls it an unattested word. For 会计师 `accountant', eight runs do the same, and five, all in the morpheme format, reject the template with \expr{UNF/<CO/<会,计>>}. Given A $=$ B $=$ 律, four of the 13 runs also fill the template, writing 律律师, instead of marking it as a failure. 
The status error on 农艺师 has a simple explanation: no template example in training has an attested fill (336 items are OOV and 850 UNF), so the models never saw `attested' as an answer in this task. Case~7 (deep recursion) favors the morpheme format. Two of its three seeds, with three epochs as with six, write 老哥们儿 $=$ \expr{SUF/<PRE/<老,SUF/<哥,们>>,儿>}, as all six commercial platforms did (Section~\ref{sec:protocol}), and no run of another format does. Two direct runs write \expr{SUF/<PRE/<老,哥>,们,儿>}, with a wrong number of arguments. Case~2 shows the clearest gap with the commercial platforms. No fine-tuned run gets any of its three trap pairs right. None writes the LEX mark for 计算/算计, which all six platforms recognized as more than a simple reversal. Almost all runs declare 喜欢 `to like' and 欢喜 `joyful' a simple reversal, whereas the gold bank analyzes 喜欢 as \expr{VO/<喜,欢>}. Given the legacy template \expr{TRY/<看,不>}, all nine three-epoch runs write the tentative 看一看 instead of the V-not-V question 看不看 $=$ \expr{PRA/<DISJ/<看,不>>}. Five of them state the v2.2 rule (``v2.2 writes it with DISJ'') on the next line. Two of the three six-epoch morpheme runs get this item right. The per-case counts are in the supplementary material.
\section{Error Analysis}\label{sec:errors}
This section examines which errors remain after fine-tuning and where they come from, answering RQ4.

\paragraph{Error types.} We classify every expression written for the analysis task of Gold, 336 items per run, by the first applicable error type (Table~\ref{tab:errortypes}). The wrong operator family is by far the largest error class, with 56--62\% of the errors in every condition. Wrong subtypes come next (8--11\% of all expressions), often between labels that are ambiguous in the bank itself: of the 280 subtype errors of the three fine-tuned variants, 108 oppose MH and MH-ADV, 62 MH and MH-CLS, and 30 CO and CO-SYN. Orientation and internal structure are rarely wrong (0--2\%).
\begin{table}[t]
\tbl{Expressions written for the analysis task of \tgold{} at the last checkpoint, classified by the first applicable error type. Base conditions: one run (336 expressions); fine-tuned conditions: three seeds pooled (1,008 expressions). B0 writes no expression for any of the 336 items.}
{\footnotesize\setlength{\tabcolsep}{3pt}
\begin{tabular}{@{}l r r r r r@{}}
\toprule
\textbf{Type} & \textbf{Rules} & \textbf{B1} & \textbf{B2} & \textbf{Direct} & \textbf{Morphemes} \\
\midrule
Correct & 48 (14\%) & 77 (23\%) & 556 (55\%) & 555 (55\%) & 530 (53\%) \\
Correct under \bwd{} equivalence & 0 (0\%) & 0 (0\%) & 3 (0\%) & 1 (0\%) & 1 (0\%) \\
No expression & 5 (1\%) & 3 (1\%) & 0 (0\%) & 6 (1\%) & 0 (0\%) \\
Character not in the word & 8 (2\%) & 9 (3\%) & 23 (2\%) & 23 (2\%) & 33 (3\%) \\
Does not generate the word & 26 (8\%) & 28 (8\%) & 12 (1\%) & 8 (1\%) & 25 (2\%) \\
Wrong only in the LEX mark & 24 (7\%) & 18 (5\%) & 36 (4\%) & 42 (4\%) & 52 (5\%) \\
Wrong operator family & 170 (51\%) & 161 (48\%) & 257 (25\%) & 275 (27\%) & 266 (26\%) \\
Wrong operator subtype & 54 (16\%) & 36 (11\%) & 108 (11\%) & 82 (8\%) & 90 (9\%) \\
Wrong orientation or structure & 1 (0\%) & 4 (1\%) & 13 (1\%) & 16 (2\%) & 11 (1\%) \\
\bottomrule
\end{tabular}}
\label{tab:errortypes}
\end{table}


\paragraph{Operator confusions.} The confusions are systematic and largely shared by the fine-tuned variants. Pooled over three seeds, the models read coordination as modification (CO $\rightarrow$ MH, 58--60 expressions), suffixation as modification (SUF $\rightarrow$ MH, 35--44) and verb--object as coordination (VO $\rightarrow$ CO, 16--28), and they make the reverse confusions too. The untrained B1 makes largely the same confusions. CO $\rightarrow$ MH is also its most frequent (69 of 336 expressions), and three more of its six most frequent (CO $\rightarrow$ VO, MH $\rightarrow$ CO and SUF $\rightarrow$ MH) are among the six most frequent of every fine-tuned variant. The full confusion counts are in the supplementary material.

\paragraph{Copy errors and a verifier.}
When the model spells a word out, it sometimes writes a different character: one of similar meaning (往往 $\rightarrow$ 常), a traditional form (仿佛 $\rightarrow$ {\CJKfamily{bsmi}彿}), the radical alone (黄金 $\rightarrow$ 钅 + 金), an English word in Latin letters (失败 $\rightarrow$ \texttt{fail} + 败) or a piece of another script. Most two-character words are single tokens, so the model must recover their characters from what it learned about the token.\cite{kaushal2022tokens,li2024cllm} We implemented a copy verifier that checks every requested word in the answer. At the first wrong character, it truncates the answer, inserts the correct character, and lets the model continue. It enforces only which characters form the word and in which order, never the operator. It restores 99--100\% of single-character perturbations of the reference answers. With the model in the loop, it changes few answers: pooled over the three test sets, it adds at most 0.8\,pp of item accuracy, for the six-epoch morpheme runs, and less than 0.1\,pp for B2. On Gold, it adds $+1.0$\,pp to the morpheme format ($[+0.3, +1.9]$) and $+1.3$\,pp to its six-epoch version ($[+0.6, +2.1]$). The gain is small partly because, once the character is restored, the model often still chooses the wrong operator. All other results are for the model alone.

\section{Discussion}\label{sec:discussion}

\paragraph{The notation is easy; the operators are hard.} After 8,016 examples and less than two GPU-hours, the fine-tuned model has internalized the syntax of SWWC-BNF: operators, arities, orientation, nesting, realization and legacy conversions. It has internalized only in part the semantics that the operators record, and the wrong operator family remains the main error  (Table~\ref{tab:errortypes}). Choosing between CO, MH, VO and SUF for a two-character word requires knowing what each morpheme means in that word and how the meanings combine; subword tokenization hides exactly this knowledge,\cite{Haslett2025} and our training data provide it only indirectly. This agrees with the difficulty LLMs have in applying treebank grammar rules when parsing.\cite{zhang2025selfcorrection}

\paragraph{The same boundaries, from annotation to fine-tuning.} The hard decisions for the model are the hard decisions for the annotators. The annotation fell to 82.6\% in its last round because the boundary between coordination and modification and the criteria for suffixes had been calibrated on more frequent words; consolidation had to unify suffix families by hand, and the independent review found CO conflated with CO-SYN (Section~\ref{sec:reliability}). The most frequent confusions of every model are CO $\rightarrow$ MH and SUF $\rightarrow$ MH, and CO against CO-SYN, the conflation the review found in the bank, is the third most common subtype error, after MH against MH-ADV and MH-CLS. 
Separable words and the subtypes of RED-DEG, left open by the review, are further cases where the grammar must fix a convention before a model can learn it. Part of the remaining error may therefore lie in the annotation rather than in the model. An agreement study in which two human annotators analyze 100 Gold words independently, which we have prepared, will estimate this ceiling.

\paragraph{Rules in context, examples and weights.} Large commercial LLMs applied the grammar from a single specification; Gemma~4~E4B needed worked examples or fine-tuning (Table~\ref{tab:main}). External prompting and weight-level fine-tuning differ in protocol, scoring and scale, so we do not frame them as a platform comparison. Within the matched conditions of this paper, rules alone are not enough for a small open model, even as a grammar in the prompt.\cite{wang2023grammar} Worked examples help, and parameter-efficient fine-tuning closes much of the remaining gap at low cost.\cite{liu2022fewshot,mosbach2023fewshot}

\paragraph{Why dedicated tokens, rationales and longer training did not help.} The dedicated tokens did not shorten the notation, and LoRA learns the plain-text notation just as well. The morpheme rationale is only as good as the senses it relies on: these were annotated by an AI assistant, and for unseen words the model writes its own, glossing 种 in 多种 `many kinds' as `to plant'. When the rationale is wrong, the operator follows it, as in other reasoning written before the answer,\cite{wei2022chain,hsieh2023distilling} and spelling out characters multiplies copy errors. Validation accuracy levels off after the second epoch, which suggests that what is missing is information the training data do not contain, not more passes over them.

\paragraph{From word patterns to a compact vocabulary.} The formal patterns that the model learns best were first identified in our earlier work on Six-Writings coding,\cite{Weigang2024} which described the repetitive (A-A, A一A, A来A去, AABB, ABAB), prefix and suffix patterns of the CA8 morphological set and solved its analogy questions by rule. SWWC-BNF turns them into operators (RED, PRA/TRY, PRA/REP, RED2, PRE and SUF) that the fine-tuned model applies almost perfectly. Words generated by such patterns need not occupy entries of an LLM vocabulary, since they can be composed from characters already in it; only lexicalized words and frequent semantic compounds, whose meaning the operators do not determine, must keep their own entries.

\paragraph{Limitations.} The in-context evaluation was a single qualitative session per platform (Section~\ref{sec:icscope}). The complementary lexicon, the inverted pairs and the morpheme senses were written by an AI assistant and checked only mechanically, and they also provide the references of Cases; since LLM annotation does not replace expert verification,\cite{tan2024large} we treat Gold, with human-verified references, as the primary measure. The references of V03 are a proposal of this project, some of its items are debatable (the orientation of 动心, the template words 星航师 and 小木师), and with 42 items its differences are rarely significant. In 33 validation items the reference gives one correction among several valid ones (Section~\ref{sec:rq2}), but removing them does not change the comparison. We fine-tuned one model of one size with one recipe, and the six-epoch direct run has a single seed. Finally, we do not yet know how far human annotators agree on the operator of a word, so the ceiling of the task is unknown.

\section{Conclusion and Next Steps}\label{sec:conclusion}
This series of studies represents Chinese characters and words with one formalism. Backus--Naur Form carries the Six Writings principle that a finite set of components generates an unbounded set of forms: SWPC-BNF writes the composition of a character as a recursive expression, and SWWC-BNF that of a word, with the same orientation markers at both levels. Every expression is a tree that names the relation between its parts, and it can be parsed, validated, compared and realized by mechanical rules.

At the word level, SWWC-BNF has been tested in three ways. Large commercial LLMs acquired version 2 from a single in-context specification, and a multi-platform pipeline with human verification annotated 3,000 high-frequency words with version 2.2. An open model of 4.5 billion effective parameters could not learn it from its rules alone, but after less than two GPU-hours of LoRA fine-tuning it applies the realization rules almost perfectly and reaches 64--67\% item accuracy on held-out human-verified words. What it learns only in part is the semantic decision at the heart of the grammar: which relation holds between the morphemes of an unseen word. That decision is also where the human annotation was hardest.

This work also shows where the limits of a formalism come from. At the character level, SWPC-BNF rests on a long tradition, from the \textit{Shuowen Jiezi} to modern character morphology,\cite{XuShen1963,WangNing2015} that has settled most questions of how a character is composed. At the word level there is no such consensus: descriptive grammars of Mandarin differ in how they classify compounds,\cite{wang1985zhongguo,liu2009,Packard2000} and boundaries such as those between suffixation and modification or between coordination and modification remain debated.\cite{arcodia2011construction} These are the boundaries on which our annotators hesitated and our models failed, and they cannot be fixed by engineering alone. Progress in Chinese language processing with LLMs therefore needs linguists as well as computer scientists, working together to settle the conventions that a computable grammar of words, and later of sentences, has to fix.

Four directions follow. (1)~\textit{Constrained decoding.} Because well-formedness and realization are mechanical, grammar-constrained decoding\cite{scholak2021picard,geng2023grammar,dong2025xgrammar} can guarantee that every expression is well formed and generates the requested word, generalizing our copy verifier as in fine-tuned extraction and morphosyntactic parsing.\cite{schmidt2025grammar,znotins2026latvian} We have implemented it with XGrammar; we expect it to remove copy errors but not wrong operator families, and hard constraints can bias the model's distribution.\cite{park2024grammar} (2)~\textit{Better lexical data:} dictionary senses verified by humans, contrastive pairs targeting the observed confusions, and conventions settled with linguists for the open boundaries. (3)~\textit{Human agreement and larger models}, with preference optimization on the model's own operator errors. (4)~\textit{A compact vocabulary and the character level:} measuring how much of current Chinese vocabularies can be generated by SWWC-BNF patterns, and integrating SWPC-BNF\cite{WeigangCosta2026,li2026SWPC} so that a model reasons about characters and words with the same notation.

\section*{Acknowledgements}
We thank the IALP 2026 reviewers for their valuable comments. This research was partially supported by the National Council for Scientific and Technological Development (CNPq, grant 302392/2026-2), the Coordenação de Aperfeiçoamento de Pessoal de Nível Superior -- Brasil (CAPES) -- Finance Code 001, and the Research Support Foundation of the Federal District (FAPDF). Yuanbao, Qwen, GPT, DeepSeek, Claude and Kimi assisted in annotating the 3,000-word set, and every annotation was verified by the authors.\cite{li2026SWWC} Claude generated the complementary lexicon, the inverted pairs and the morpheme senses used for training and as references of the Cases test set (Section~\ref{sec:data}), and assisted with language editing. The authors reviewed all AI-generated content and take full responsibility for the paper.

\section*{ORCID}

\noindent Li Weigang\,\orcidlink{0000-0003-1826-1850}\ \url{https://orcid.org/0000-0003-1826-1850}\\
Felipe Ofugi Hara\,\orcidlink{0009-0000-7844-5083}\ \url{https://orcid.org/0009-0000-7844-5083}\\
Ana Sofia Schweizer Silvestre\,\orcidlink{0000-0002-7219-986X}\ \url{https://orcid.org/0000-0002-7219-986X}\\
Jaqueline Vasconcelos Braga\,\orcidlink{0009-0004-7970-9473}\ \url{https://orcid.org/0009-0004-7970-9473}\\
Claudio Reis Rodrigues\,\orcidlink{0009-0001-7302-0534}\ \url{https://orcid.org/0009-0001-7302-0534}\\
Wellington J. de S. Rodrigues\,\orcidlink{0009-0007-3963-5870}\ \url{https://orcid.org/0009-0007-3963-5870}






\bibliographystyle{ws-ijalp}
\bibliography{SWWC_sample.bib,references}

\end{CJK}
\end{document}